%% file: main.tex
\documentclass[10pt,twocolumn,letterpaper]{article}

\usepackage[pagenumbers]{cvpr} 

\input{preamble}

\definecolor{cvprblue}{rgb}{0.21,0.49,0.74}
\usepackage[pagebackref,breaklinks,colorlinks,allcolors=cvprblue]{hyperref}
\usepackage{fontawesome5} 

\def\confName{CVPR}
\def\confYear{2027}

\title{DexUnity: Towards Unified Cross-Embodiment World Models for Dexterous Manipulation}

\author{
    \begin{tabular}{c}
        \textbf{
            Junbin Xie$^{1,2}$,
            Kaixi Zhou$^{3}$,
            Zhuo Li$^{1}$,
            Mingyue Zhou$^{1,2}$
        }\\[3pt]
        \textbf{
            Ruibing Hou$^{1}$\thanks{Corresponding author.},
            Hong Chang$^{1,2}$,
            Shiguang Shan$^{1,2}$
        }\\[6pt]
        $^{1}$Institute of Computing Technology, Chinese Academy of Sciences\\
        $^{2}$University of Chinese Academy of Sciences\\
        $^{3}$University of Science and Technology Beijing\\[3pt]
        \href{https://griseo-cyber.github.io/DexUnity/}{\faGithub\enspace\textbf{Project Page}}
    \end{tabular}
}

\makeatletter
\apptocmd{\@maketitle}{%
  \begin{center}
    \begin{minipage}{\textwidth}
      \centering
      \includegraphics[width=\linewidth]{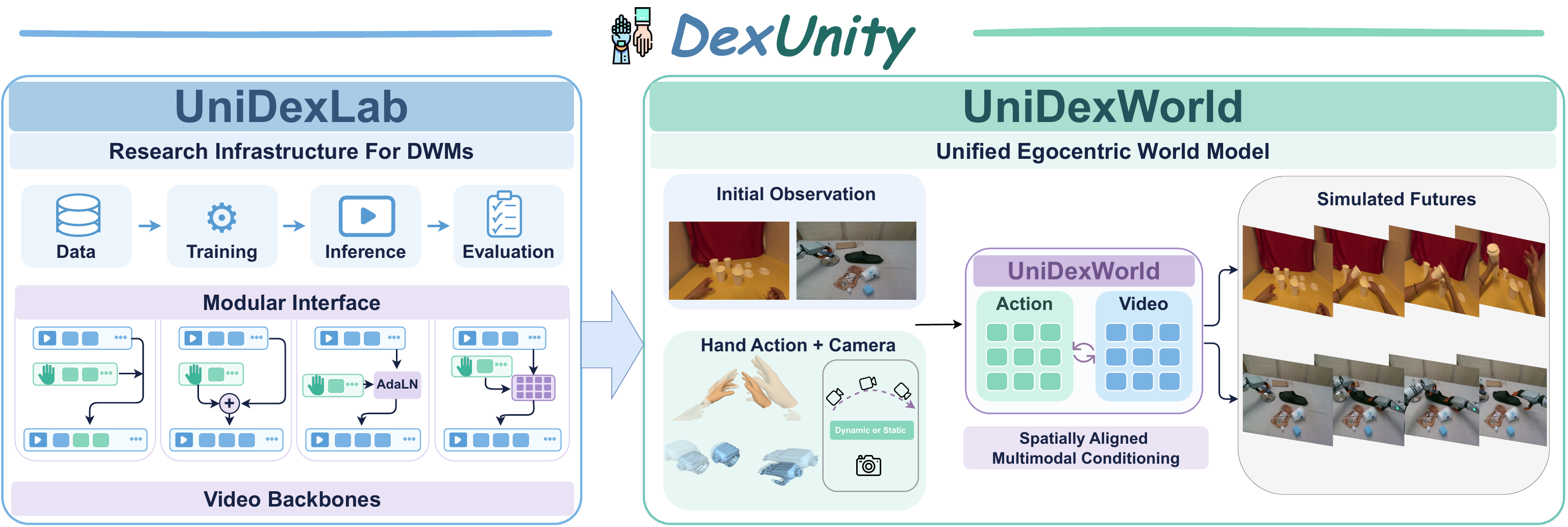}
      \captionof{figure}{\textbf{Overview of DexUnity}. \textbf{UniDexLab} (left) provides research infrastructure for dexterous world models, spanning data, training, inference, and evaluation. \textbf{UniDexWorld} (right) is a unified egocentric world model that takes action sequences from either human hands or dexterous robotic hands as input and generates videos of the resulting manipulation along specified camera trajectories.}
      \label{fig:teaser}
    \end{minipage}
  \end{center}
}{}{}
\makeatother

\begin{document}
\maketitle
\input{sec/0_abstract}    
\input{sec/1_intro}
\input{sec/2_related_work}
\input{sec/4_unidexworld}
\input{sec/3_unidexlab}
\input{sec/5_experiments}
\input{sec/6_conclusion}
{
    \small
    \bibliographystyle{ieeenat_fullname}
    \bibliography{main}
}

\clearpage
\appendix
\input{sec/supp}

\end{document}

%% file: preamble.tex
\usepackage{microtype}



%% file: sec/0_abstract.tex
\begin{abstract}
Action-conditioned video world models predict future visual observations given candidate actions, offering a promising paradigm for robotic planning and learning. In dexterous manipulation, accurate prediction requires capturing fine-grained finger coordination, since subtle changes in hand kinematics can alter hand–object contacts and subsequent object motion. Collecting diverse demonstrations with dexterous robotic hands at scale remains costly. Egocentric human videos offer abundant examples of finger coordination and hand–object interactions, while robot demonstrations ground predictions in the kinematics and visual appearance of the target robot. To this end, we propose DexUnity, a framework that combines these complementary data sources for action-conditioned video prediction. Within DexUnity, UniDexLab systematically evaluates action representations and conditioning strategies, and UniDexWorld uses a shared geometric representation of human and robotic hand actions to predict future egocentric video frames conditioned on hand actions and camera trajectories. UniDexWorld consistently outperforms video prediction baselines across human and robot datasets. Experiments with Human-to-Dex demonstrate cross-embodiment transfer by synthesizing videos of dexterous robotic manipulation conditioned on hand actions extracted from human demonstrations. Code and model weights will be soon released.

\end{abstract}

%% file: sec/1_intro.tex
\section{Introduction}
\label{sec:intro}
Action-conditioned video world models predict the visual consequences of physical actions. Given an initial observation and a candidate action sequence, these models generate videos of how an interaction may unfold \cite{yang2024unisim}. By anticipating the outcomes of actions before execution, these models can support trajectory evaluation \cite{guo2026ctrlworld,gao2026dreamdojo}, predictive policy optimization \cite{jiang2026world4rl}, and the synthesis of diverse interaction data for robot learning \cite{jang2025dreamgen,yan2026egogenesis}.

Dexterous manipulation is an important setting for action-conditioned prediction because subtle changes in finger motion can alter hand–object contacts and affect how an object moves. Yet collecting robotic demonstrations that capture this variability is costly and labor-intensive \cite{hoque2026egodex}. Egocentric human videos offer an abundant source of natural dexterous interactions. Modeling human and robotic manipulation within a shared framework could therefore help leverage human demonstrations to learn hand–object interaction dynamics for robotic action prediction.

Despite recent advances in action-conditioned video generation \cite{nvidia2025worldsimulation,zhu2025irasim,gu2026geniworld,guo2026ctrlworld}, building a world model for both human and dexterous robotic hands presents two challenges. \textbf{First, the model must accommodate heterogeneous action spaces.} Human and robotic hands differ in morphology, kinematic structure, and joint configuration. A shared action representation must provide a common interface while retaining embodiment-specific motion and geometry.
\textbf{Second, the model must spatially ground fine-grained actions.} Small changes in finger configuration can shift contact locations and produce different object motions. The conditioning mechanism must therefore preserve detailed hand geometry and associate local action cues with the corresponding regions of the generated video.
Collectively, these challenges raise a fundamental question: how can a unified world model bridge heterogeneous embodiments while accurately capturing hand geometry and aligning action conditions with visual interactions?

Beyond these modeling challenges, systematic investigation into dexterous manipulation world models remains limited. Existing studies diverge substantially across data preprocessing pipelines, action representations, conditioning mechanism and video generation backbones, precluding fair comparisons and systematic analysis. In particular, it remains unclear how different action representations interact with conditioning strategies, and which combinations are most effective for action-conditioned video generation. This motivates a unified, modular research infrastructure that supports flexible component configurations, controlled comparisons studies, and standardized evaluation, thereby establishing a reproducible foundation for advancing dexterous manipulation world modeling.

To address these gaps, we present \textbf{DexUnity}, a unified framework comprising two complementary components: \textbf{UniDexWorld} and \textbf{UniDexLab}. \textbf{UniDexWorld} is an egocentric world model for human and robotic dexterous hands, enabling cross-embodiment prediction of manipulation dynamics. Specifically, it introduces a shared visual-action representation that projects heterogeneous embodiment motions into a common visual space, coupled with a spatially aligned multimodal conditioning mechanism that establishes explicit correspondence between action signals and generated video content. Additionally, to facilitate human-to-robot knowledge transfer, we adopt a two-stage training strategy: pretraining on large-scale human manipulation videos to learn generalizable hand–object interaction priors, followed by fine-tuning on robotic demonstrations interleaved with human replay to adapt these priors to robotic embodiments.
Complementing UniDexWorld, \textbf{UniDexLab} provides a modular and extensible research infrastructure for systematically investigating design choices in dexterous manipulation world models. It supports plug-and-play combinations and controlled ablations of action representations, conditioning strategies, and generative backbones through unified training pipelines and standardized evaluation protocols.

We conduct extensive experiments to evaluate UniDexWorld in UniDexLab infrastructure. UniDexWorld demonstrates strong cross-embodiment prediction of dexterous manipulation dynamics across both human and robotic hands. 
We also introduce \textbf{Human-to-Dex}, a pipeline that uses UniDexWorld to generate robotic manipulation videos conditioned on human demonstrations, and use it to investigate the potential of human demonstrations as a source of synthetic robotic manipulation data.

Our contributions can be summarized as follows: (1) We introduce UniDexWorld, a unified egocentric world model that combines a shared visual-action representation with spatially aligned multimodal conditioning to predict manipulation outcomes for human and dexterous robotic hands. (2) We develop UniDexLab and use it to conduct controlled comparisons of action representations and conditioning mechanisms, identifying an effective configuration and documenting a reproducible training recipe. (3) We evaluate action-conditioned video generation across human and robotic embodiments and introduce Human-to-Dex to study robotic manipulation video synthesis from human demonstrations.

%% file: sec/2_related_work.tex
\section{Related Work}
\label{sec:related_work}
\textbf{Action-Conditioned World Models.} Action-conditioned video models predict visual interaction from observations and control signals. UniSim \cite{yang2024unisim} unifies heterogeneous data to simulate high-level instructions and low-level controls,  while IRASim \cite{zhu2025irasim} enhances action–frame alignment in robot manipulation via frame-level conditioning. These works highlight action representation and temporal alignment as key design choices. We extend this paradigm to a unified predictor for human and robotic hands, jointly modeling finger geometry and dynamic egocentric camera motion.
Specifically, dexterous human world models treat hand articulation an the primary driver of scene changes. DWM \cite{kim2026dwm} conditions video diffusion on rendered hand meshes and static-scene projections, whereas EgoHOI \cite{li2026egohoi} synthesizes interactions from hand pose, ego-motion, and initial object states. Alternatively, DexWM \cite{goswami2026dexwm} predicts future latent states using finger keypoints and a hand-consistency loss. DexAC-WM \cite{yuan2026dexacwm} preserves action structure through local refinement and global modulation. However, these methods remain restricted to human hands. Building on explicit hand conditioning, we introduce a shared rendering interface bridging human and robotic dexterous hands, and systematically evaluate practical conditioning configurations.

\noindent\textbf{Human-to-Robot Transfer.} Transferring dexterous skills from humans to robots requires bridging distinct kinematic structures. DexMV \cite{qin2022dexmv} reconstructs hand–object motion from human videos to translate demonstrations for imitation learning, whereas DexCap \cite{wang2024dexcap} captures wrist and finger motion with a portable system, which DexIL retargets via inverse kinematics and point-cloud observations. 
Video world models offer a complementary route through synthetic experience: DreamGen \cite{jang2025dreamgen} generates robot videos and infers pseudo-actions using an inverse dynamics model or a latent action model, while DreamDojo \cite{gao2026dreamdojo} pretrains on large-scale human videos with latent proxy actions before adapting to robot data. Building on our proposed model, we directly enable this cross-embodiment transfer, demonstrating the potential of world models to synthesize robot data from human experience.

%% file: sec/4_unidexworld.tex
\section{UniDexWorld: A Unified Egocentric World Model for Human and Robotic Dexterous Manipulation}
\label{sec:unidexworld}
\begin{figure*}[t]
    \centering
    \includegraphics[width=\textwidth]{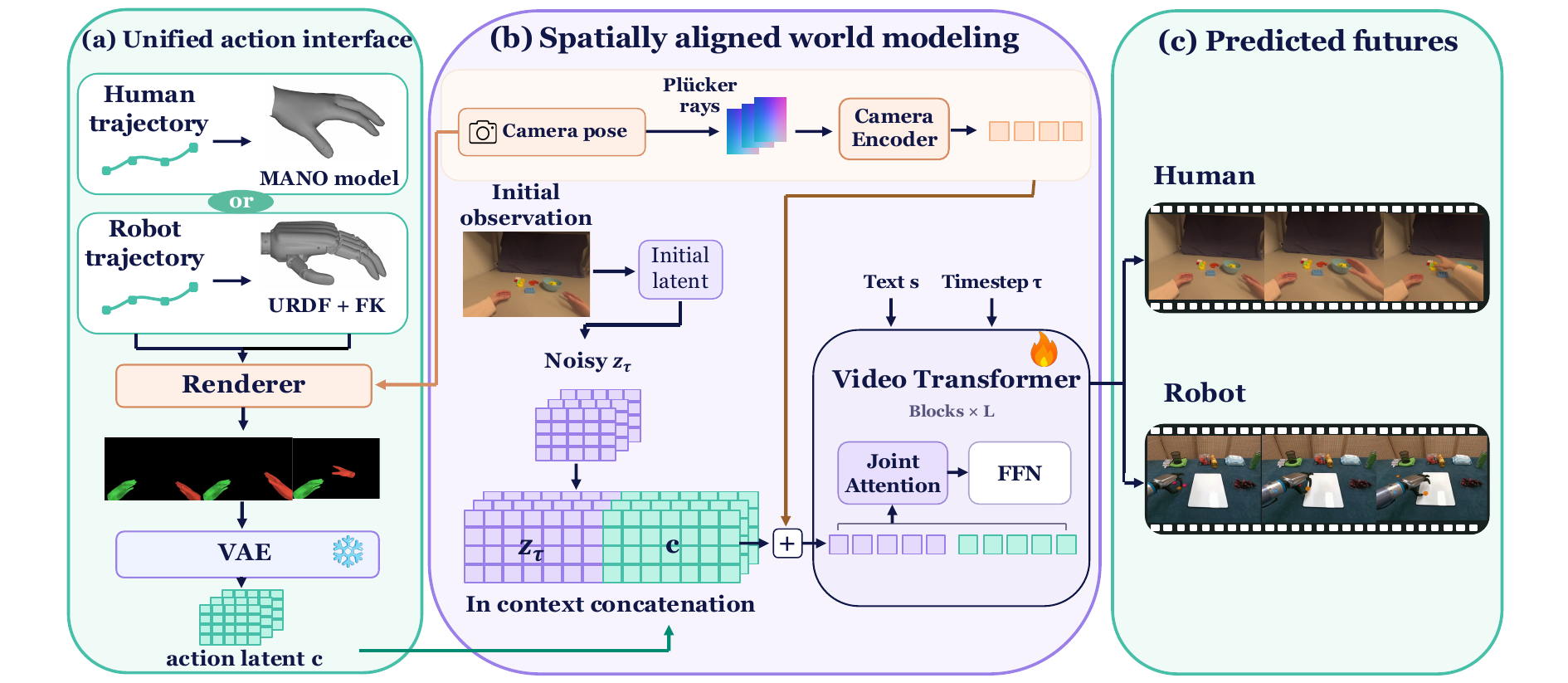}
    \caption{\textbf{Overview of UniDexWorld.}
     \textbf{(a) Unified action interface.}
Human hand trajectories are reconstructed using MANO, and robotic hand trajectories are reconstructed via forward kinematics using a URDF model.
The reconstructed trajectories are rendered in a shared geometric representation and encoded by a frozen VAE into action latents $\mathbf{c}$.
\textbf{(b) Spatially aligned world modeling.}
The action latents $\mathbf{c}$ are concatenated \textit{in context} with the noisy video latents $\mathbf{z}_{\tau}$, which are initialized using the initial observation.
A video transformer jointly attends to the concatenated latents, incorporates camera features encoded from Plücker rays, and is conditioned on text $s$ and diffusion timestep $\tau$.
\textbf{(c) Predicted futures.}
The model generates future egocentric videos of both human and robotic hand manipulation.}
    \label{fig:unidexworld}
\end{figure*}
Dexterous world models predict the visual consequences of dexterous manipulation across human and robotic hands. In this section, we introduce UniDexWorld, as shown in \cref{fig:unidexworld}.

\noindent
\textbf{Problem Formulation.} Let \(e \in \{\mathrm{h}, \mathrm{r}\}\) denote the embodiment type, corresponding to human \(\mathrm{h}\) and robotic   \(\mathrm{r}\) hands. For each episode,
we denote an egocentric video sequence as \(V^e = \{I_i^e\}_{i=0}^{T-1}\), an embodiment-specific action trajectory as \(A^e = \{a_i^e\}_{i=0}^{T-1}\), and a camera trajectory as \(\mathcal{C} = \{(K_i, T_i)\}_{i=0}^{T-1}\).  Here, \(I_i^e \in \mathbb R^{3\times H\times W}\) is the RGB frame at timestep $i$, \(a_i^e\) is the corresponding control action, and \(K_i\in\mathbb R^{3\times 3}\) and \(T_i\in \mathbb R^{4\times 4}\) denote the camera intrinsics and camera-to-world extrinsics, respectively. Given a task instruction \(s\), our goal is to learn a unified action-conditioned world model that predicts future frames from the initial observation, action trajectory, camera motion, and instruction:
\begin{equation}
p_\theta\left(I_{1:T-1}^e
\mid I_0^e,A^e,\mathcal{C},s\right), e \in\{\mathrm{h}, \mathrm{r}\}.
\end{equation}
We model this distribution in the latent space \cite{rombach2022ldm} of a frozen pretrained video VAE \cite{kingma2014autoencoding}, whose encoder \(\mathcal E\) maps \(V^e\) to  \(z=\mathcal E(V^e)\in\mathbb R^{t\times d\times h\times w}\). Following rectified-flow \cite{liu2023rectifiedflow}, we form the interpolated latent:
\begin{equation}
z_\tau=(1-\tau)z+\tau\epsilon,
\quad
\epsilon\sim\mathcal N(0,I),
\quad
\tau\sim\mathcal U(0,1).
\end{equation}
with target velocity \(u_\tau=\epsilon-z\). With conditions \(\mathcal B=\{I_0^e,A^e,\mathcal C,s\}\), the network predicts the velocity field \(v_\theta(z_\tau,\tau;\mathcal B)\) and is trained via a masked flow-matching objective:
\begin{equation}
\mathcal L=
\mathbb E_{z,\epsilon,\tau}
\left[\lambda(\tau)\frac{\left\|M\odot\left(v_\theta(z_\tau,\tau;\mathcal B)-u_\tau
\right)\right\|_2^2}{
\|M\|_1}
\right],
\end{equation}
where \(\lambda(\tau)\) is the timestep-dependent weight, and \(M\) is a binary mask selecting valid future latents while excluding the conditioning initial frame and padded temporal tokens.

\subsection{Unified Geometric Action Representation}
\label{sec:3_1}
\textbf{Embodiment-Specific Geometric Reconstruction.}
Because human and robotic hands differ in kinematic structures and action parameterizations, we map embodiment-specific actions $A^e$ into a shared 3D geometric space by reconstructing their articulated meshes via respective kinematic models.
For human hands ($e=\mathrm{h}$), each action $a_i^{\mathrm{h}} = (\phi_i, G_i^{\mathrm{h}})$ specifies the joint pose $\phi_i$ and global root transformation $G_i^{\mathrm{h}}$. Given static shape parameters $\beta$, we reconstruct the 3D hand mesh via the parametric MANO model (\(\mathcal M_{\mathrm{MANO}}\)) \cite{romero2017mano}:
\begin{equation} 
\mathcal M_i^{\mathrm h}=G_i^{\mathrm h}\mathcal M_{\mathrm{MANO}}(\phi_i,\beta),
\end{equation}
For robotic hands ($e=\mathrm{r}$), each action $a_i^{\mathrm{r}} = (q_i, G_i^{\mathrm{r}})$ comprises joint positions $q_i \in \mathbb{R}^J$ ($J$ actuated DoFs) and the root transformation $G_i^{\mathrm{r}}$. Using the robot's Unified Robot Description Format (URDF) model, we apply forward kinematics $\operatorname{FK}_k(q_i) \in SE(3)$ to transform each local link mesh $\mathcal{M}_k$ into the world frame and assemble the complete hand geometry:
\begin{equation}
\mathcal M_i^{\mathrm r}=\bigcup_{k=1}^{K}
G_i^{\mathrm r}\operatorname{FK}_k(q_i)\mathcal M_k.
\end{equation}
where \(K\) denotes the number of robot links.
Together, these reconstructions unify heterogeneous action trajectories into a standardized sequence of 3D hand meshes $\mathcal{M}^e = \{\mathcal{M}_i^e\}_{i=0}^{T-1}$ for $e \in \{\mathrm{h}, \mathrm{r}\}$.

\noindent
\textbf{Camera-Aligned Action Representation.}
Given the reconstructed 3D hand mesh sequence \(\mathcal M^e=\{\mathcal M_i^e\}_{i=0}^{T-1}\), we render the hand geometries from the corresponding camera  trajectory to obtain a camera-aligned RGB action video.  At each timestep $i$, we transform $\mathcal{M}_i^e$ into the camera frame via $T_i^{-1}$, project it onto the image plane using $K_i$, and rasterize visible surfaces against a black background:
\begin{equation}
U_i^e =\mathcal R(\mathcal M_i^e,K_i,T_i)\in\mathbb R^{3\times H\times W},
\end{equation}
where \(\mathcal R\) denotes the mesh rendering operator. We assign distinct colors to the left and right hands to disambiguate handedness and bimanual interactions. Repeating this across all timesteps yields the camera-aligned action video
$U^e=\{U_i^e\}_{i=0}^{T-1}\in\mathbb R^{T\times 3 \times H\times W}$.
Finally, we encode $U^e$ using the same frozen video VAE encoder $\mathcal{E}$ to extract action latents $c^e = \mathcal{E}(U^e) \in \mathbb{R}^{t\times d\times h\times w}$ ($e \in \{\mathrm{h}, \mathrm{r}\}$). Sharing the encoder projects the control signal and target video into a common latent space, bridging the modality gap and enabling pixel-aligned conditioning for future prediction.

\subsection{Spatially Aligned Multimodal Conditioning}
\label{se:3_2}
\noindent
\textbf{Spatially Aligned Action-Video Conditioning.} 
To condition generation on the rendered action video, we concatenate the noisy target latent $z_\tau \in \mathbb{R}^{t\times d\times h\times w}$ and clean action latent $c^e \in \mathbb{R}^{t\times d\times h\times w}$ along the width dimension:
\begin{equation}
\widetilde z_\tau =\operatorname{Concat}_W(z_\tau,c^e)
\in \mathbb R^{t\times d\times h\times 2w}.
\end{equation}
Arranging the target and action latents as side-by-side panels preserves the native spatiotemporal topology of both streams while unifying them into a single token sequence. Unlike channel-wise concatenation—which collapses cross-modal interactions into local, static linear projections—spatial concatenation allows every target video token to directly attend to all action tokens across space and time via the Transformer's global self-attention \cite{vaswani2017attention}. This enables the model to capture non-local, fine-grained correspondences, such as how finger articulations in one region induce object displacement or occlusion in adjacent regions over future frames, without introducing extra cross-attention layers or disrupting pretrained diffusion backbones. We then apply patch embedding \cite{dosovitskiy2021vit} $\mathcal{P}$ to obtain joint patch tokens $x_{\mathrm{patch}} = \mathcal{P}(\widetilde{z}_\tau) \in \mathbb{R}^{t_p\times D\times h_p\times 2w_p}$, where $(t_p, h_p, w_p)$ are the per-panel patch grid dimensions and $D$ is the hidden dimension.

To enforce explicit spatial alignment across the two panels, we apply shared 3D rotary position embeddings (RoPE) \cite{su2024roformer}, assigning aligned target and action tokens identical local spatiotemporal coordinates:
\begin{equation}
\mathbf r^{\mathrm{tgt}}_{\ell,m,n}=\mathbf r^{\mathrm{act}}_{\ell,m,n}=\left(\ell,m,n\right).
\end{equation}
Here, \((\ell,m,n)\) indexes the temporal, vertical, and horizontal patch positions within each panel. Despite their distinct horizontal offsets in the concatenated map, co-located target and action tokens experience zero relative positional distance under 3D RoPE, directly facilitating pixel-aligned attention across modalities.

\noindent
\textbf{Camera Pose Conditioning.}
Because egocentric viewpoint shifts directly alter scene observations \cite{xie2026generatedreality}, we encode camera geometry via a Plücker ray representation \cite{he2025cameractrl}. From the intrinsics $K_i$ and extrinsics $T_i$, we construct a per-frame 6-channel Plücker ray map $P_i \in \mathbb{R}^{6\times H\times W}$ and stack them temporally into $P \in \mathbb{R}^{T\times 6\times H\times W}$. 
A residual temporal convolutional encoder \cite{he2016resnet}  $\mathcal{E}_{\mathrm{cam}}$ then extracts spatially aligned camera features $g = \mathcal{E}_{\mathrm{cam}}(P) \in \mathbb{R}^{t_p\times D\times h_p\times w_p}$. To match the dual-panel visual tokens, we duplicate $g$ along the width dimension and add it element-wise to $x_{\mathrm{patch}}$:
$
x_{\mathrm{in}}
=
x_{\mathrm{patch}}
+
\operatorname{Concat}_W(g,g)
\in
\mathbb R^{t_p\times D\times h_p\times 2w_p}.
$
This shared camera conditioning provides consistent geometric information to both panels, enabling the Transformer to jointly model hand-object interactions and viewpoint variations.

\noindent
\textbf{Multimodal Video Prediction.}
The resulting visual features \(x_{\mathrm{in}}\) are fed into the video Transformer, together with the text instruction \(s\) and flow-matching timestep \(\tau\). Processed jointly via self-attention, the network predicts the target velocity field. At inference, we integrate the predicted velocity field from Gaussian noise via an ODE solver and decode the resulting latent into RGB frames using the frozen VAE decoder.

\subsection{Cross-Embodiment World Model Learning}
\label{sec:3_3}
Because human demonstrations are far more abundant than robotic data, we adopt a two-stage training curriculum to learn a unified cross-embodiment world model. In the first stage, we pretrain on large-scale human manipulation videos to acquire general priors of dexterous articulation, hand–object interactions, and visual dynamics. In the second stage, we adapt the model to robotic manipulation via joint co-training on human and robot data at a balanced 1:1 ratio per epoch. Retaining human data prevents catastrophic forgetting, enabling the model to master robot-specific kinematics while preserving human prediction capabilities within a shared representation.

%% file: sec/3_unidexlab.tex
\section{UniDexLab: A Research Infrastructure for Dexterous World Models}
\label{sec:unidexlab}
\textbf{Overview.} Despite rapid progress in dexterous world models, the field remains fragmented across disparate model integrations. To bridge this gap, we introduce \textbf{UniDexLab}, a modular and extensible research infrastructure providing an end-to-end pipeline spanning data preprocessing, training, inference, and evaluation. At the data level, it synchronizes RGB observations, hand trajectories, and camera parameters via shared frame indices for consistent multimodal alignment. At the model level, it decouples action conditioning from video generation through two standardized interfaces: a conditioning interface abstracting action representations and injection mechanisms, and a backbone interface encapsulating latent spaces, token layouts, and feature fusion operations. This modular decoupling allows diverse action representations, conditioning strategies, and video backbones to be freely combined for controlled benchmarking while enabling seamless integration of new modules.

\subsection{Action-Conditioning Design Space}
\label{sec:4_1}
\begin{table}[t]
\centering
\caption{Representative methods for different action conditioning strategies in video world models.}
\label{tab:action_injection_prior_work}
\small
\begin{tabular}{@{}p{0.45\columnwidth}p{0.49\columnwidth}@{}}
\toprule
\textbf{Injection Strategy} & \textbf{Representative Works} \\
\midrule
Channel Concatenation
& GeniWorld \cite{gu2026geniworld}, DWM \cite{kim2026dwm} \\
VACE-Style
& Wan-VACE \cite{jiang2025vace} \\
AdaLN-Style
& IRASim \cite{zhu2025irasim}, Cosmos2.5 \cite{nvidia2025worldsimulation}\\
Cross-Attention
& Ctrl-World \cite{guo2026ctrlworld} \\
\bottomrule
\end{tabular}
\end{table}
\begin{figure}[t]
    \centering
    \includegraphics[width=\linewidth]{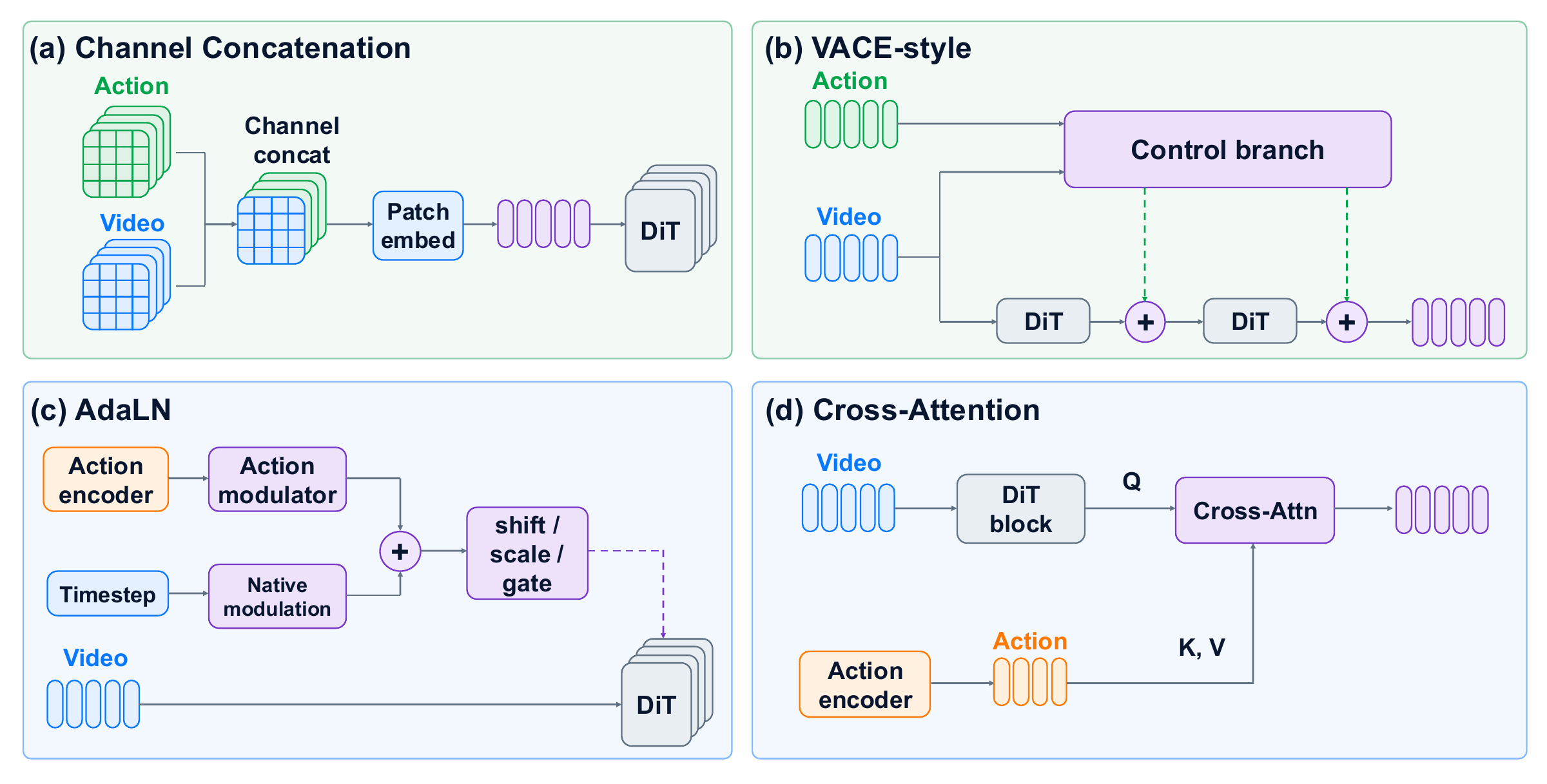}
    \caption{\textbf{Action conditioning strategies.}
(a) Channel concatenation, (b) VACE-style residual conditioning, (c) adaptive layer normalization (AdaLN), and (d) cross-attention.
Blue, green, orange, and purple indicate video latents, action latents, numerical action tokens, and joint tokens, respectively.}
    \label{fig:action-conditioning}
\end{figure}

Action conditioning in dexterous world models comprises two design dimensions: action representation (how actions are encoded) and action injection (how actions are integrated into the video backbone).
For action representation, we study two paradigms: numerical action representation, which encodes trajectories as compact temporal sequences $A \in \mathbb{R}^{T\times D_a}$; and visual action representation, which renders 3D hand meshes into camera-aligned control videos (following UniDexWorld) and encodes them via a frozen video VAE into spatial action latents $c \in \mathbb{R}^{t\times d\times h\times w}$ that preserve spatiotemporal hand geometry.
Beyond UniDexWorld's in-context width concatenation, UniDexLab systematically evaluates four representative injection strategies (\cref{tab:action_injection_prior_work,fig:action-conditioning}):

\noindent
\textbf{Channel Concatenation.}
This strategy fuses visual action latents $c$ and noisy video latents $z_\tau$ along the channel dimension prior to patch tokenization:
\begin{equation}
X^{\mathrm{ch}}
=\operatorname{Concat}_C(z_\tau,c)
\end{equation}
Mapping both modalities into a single token stream enables joint processing within the backbone Transformer.

\noindent
\textbf{VACE-Style Conditioning.} 
This strategy introduces a parallel control branch that extracts spatial action features and injects them into selected backbone blocks via residual connections. Given video tokens $X_0 = \Phi(z_\tau)$ and action tokens $X^c = \Phi_a(c)$, the control branch is initialized as $H_0 = X^c W_{\mathrm{in}} + X_0$ and iteratively updates target backbone blocks $B_{b_j}$:
\begin{equation}
\begin{aligned}
H_{j+1} = \widetilde{B}_j(H_j), 
X_{b_j+1} = B_{b_j}(X_{b_j})
+ H_{j+1}W_j^{\mathrm{out}}.
\end{aligned}
\end{equation}
where $\widetilde{B}_j$ denotes the $j$-th control block and $W_{\mathrm{in}}, W_j^{\mathrm{out}}$ are linear projections.

\noindent
\textbf{AdaLN-Style Conditioning.} This strategy modulates backbone features via AdaLN\cite{peebles2023dit}. Each action token $a_\ell$ at temporal index $\ell$ predicts modulation increments $\Delta_\ell = f_{\mathrm{mod}}(a_\ell)$—comprising six $D$-dimensional shift, scale, and gate vectors for self-attention and FFN sublayers—which are added to the timestep-dependent modulation parameters $m_b(\tau)$ of block $B_b$:
\begin{equation}
\begin{aligned}
&\Delta_\ell = f_{\mathrm{mod}}(a_\ell), \quad m_{b,\ell} = m_b(\tau)+\Delta_\ell, \\
&X_{b+1} = B_b(X_b;m_{b,\ell}).
\end{aligned}
\end{equation}
Broadcasting $\Delta_\ell$ across all spatial tokens at step $\ell$ achieves temporally aligned control without increasing sequence length.

\noindent
\textbf{Cross-Attention Conditioning.} 
This strategy maintains separate video and numerical action streams, enabling explicit cross-modal retrieval at selected backbone blocks. Given intermediate block features $Y_b = B_b(X_b)$, video queries attend to action keys and values:
\begin{equation}
\begin{aligned}
& Q_b = \operatorname{LN}(Y_b)W_b^Q, K_b = AW_b^K, V_b=AW_b^V\\
&X_{b+1}=Y_b+
\operatorname{softmax}\left(
\frac{Q_bK_b^\top}{\sqrt{d_a}}
\right)V_bW_b^O.
\end{aligned}
\end{equation}
where $W_b^{\{Q,K,V,O\}}$ are learnable projections and $d_a$ is the attention dimension, allowing video tokens to aggregate relevant temporal action cues.

Through this unified evaluation, UniDexLab isolates the trade-offs across action representations and injection mechanisms to inform standardized conditioning design.

\subsection{Unified Evaluation Protocol}
\label{sec:4_2}
UniDexLab establishes a standardized evaluation protocol with unified preprocessing, inference settings, and metric computation. All models are evaluated on identical held-out clips given the same initial frames, action trajectories, and camera parameters, isolating the effects of action representations, conditioning mechanisms, and video backbones.

We assess generated videos across three dimensions: \textbf{appearance quality}, \textbf{geometric consistency}, and \textbf{hand-pose accuracy}. Specifically, appearance fidelity is measured via PSNR, SSIM \cite{wang2004ssim}, LPIPS \cite{zhang2018lpips}, and DINO-based features \cite{simeoni2026dinov3} to capture pixel-level reconstruction quality and perceptual similarity. Geometric consistency is assessed through depth, camera pose, and optical-flow errors to quantify 3D scene structure and temporal dynamics. Hand-pose accuracy is assessed by extracting 3D hand poses with HaMeR \cite{pavlakos2024hamer} and computing Mean Per-Joint Position Error (MPJPE) and Hand Missing Rate (MR) against ground-truth trajectories. Detailed metric definitions are provided in the Appendix.

%% file: sec/5_experiments.tex
\section{Experiments}
\label{sec:experiments}
\begin{table*}[t]
  \centering
  \small
  \caption{\textbf{Comparation results on Benchmarks.} \textbf{Bold} and \underline{underlined} indicate the best and second-best scores. 10\% data means training with 10\% of the data for only 300 steps.}
  \label{tab:comparation}
  \setlength{\tabcolsep}{3pt}
  \resizebox{0.95\textwidth}{!}{%
  \begin{tabular*}{\textwidth}{@{\extracolsep{\fill}}lrrrrrrrrr@{}}
    \toprule
    & \multicolumn{4}{c}{\textbf{Quality}} & \multicolumn{3}{c}{\textbf{Geometry}} & \multicolumn{2}{c}{\textbf{Hand Accuracy}} \\
    \cmidrule(lr){2-5}\cmidrule(lr){6-8}\cmidrule(l){9-10}
    \textbf{Methods} & \shortstack{PSNR $\uparrow$} & SSIM $\uparrow$ & LPIPS $\downarrow$ & DINO $\uparrow$ & Depth-Err $\downarrow$ & Cam-Err $\downarrow$ & Flow-Err $\downarrow$ & \shortstack{MPJPE(mm) $\downarrow$} & \shortstack{MR(\%) $\downarrow$} \\
    \midrule
    \multicolumn{10}{@{}l}{\textbf{EgoDex}} \\
    InterDyn \cite{akkerman2025interdyn} & 23.5549 & 0.8238 & 0.2196 & 0.8082 & 21.3351 & 0.0281 & 1.6076 & \underline{35.59} & \underline{46.50} \\
    HandWorld \cite{sun2026handworld} & \underline{24.7207} & 0.8262 & \underline{0.1755} & \underline{0.8842} & \underline{17.8276} & \underline{0.0219} & \underline{1.4256} & 39.29 & 54.82 \\
    RynnWorld-Teleop \cite{zhao2026rynnworldteleop} & 24.4700 & \underline{0.8265} & 0.1980 & 0.8238 & 20.0586 & 0.0332 & 1.8196 & 40.19 & 56.03 \\
    UniDexWorld (ours) & \textbf{29.7652} & \textbf{0.9062} & \textbf{0.0697} & \textbf{0.9426} & \textbf{10.3851} & \textbf{0.0123} & \textbf{0.6435} & \textbf{17.37} & \textbf{12.56} \\
    \midrule
    \multicolumn{10}{@{}l}{\textbf{EgoSteer-RealWorld}} \\
    Wan2.2-Control-5B \cite{wan2025wan} & 22.2989 & 0.7653 & 0.1295 & 0.9065 & 15.8304 & 0.0042 & 0.5055 & --- & --- \\
    UniDexWorld (ours) & \textbf{24.5256} & \textbf{0.8287} & \textbf{0.0852} & \textbf{0.9381} & \textbf{12.0441} & \textbf{0.0033} & \textbf{0.2874} & --- & --- \\
    \midrule
    \multicolumn{10}{@{}l}{\textbf{VITRA-TeleData}} \\
    Wan2.2-Control-5B \cite{wan2025wan} & 19.0616 & 0.8151 & 0.1885 & 0.8252 & \underline{28.5514} & 0.0084 & 0.7796 & --- & --- \\
    UniDexWorld (zero-shot) & \underline{19.0762} & \underline{0.8292} & \underline{0.1855} & \underline{0.8442} & 29.6825 & \underline{0.0081} & \underline{0.6716} & --- & --- \\
    UniDexWorld (10\% data) & \textbf{21.6739} & \textbf{0.8642} & \textbf{0.1149} & \textbf{0.9178} & \textbf{18.7503} & \textbf{0.0064} & \textbf{0.2855} & --- & --- \\
    \bottomrule
  \end{tabular*}
  }
\end{table*}

\subsection{Experimental Setting}
\label{sec:5_1}
\begin{figure}[t]
    \centering
    \includegraphics[width=\linewidth]{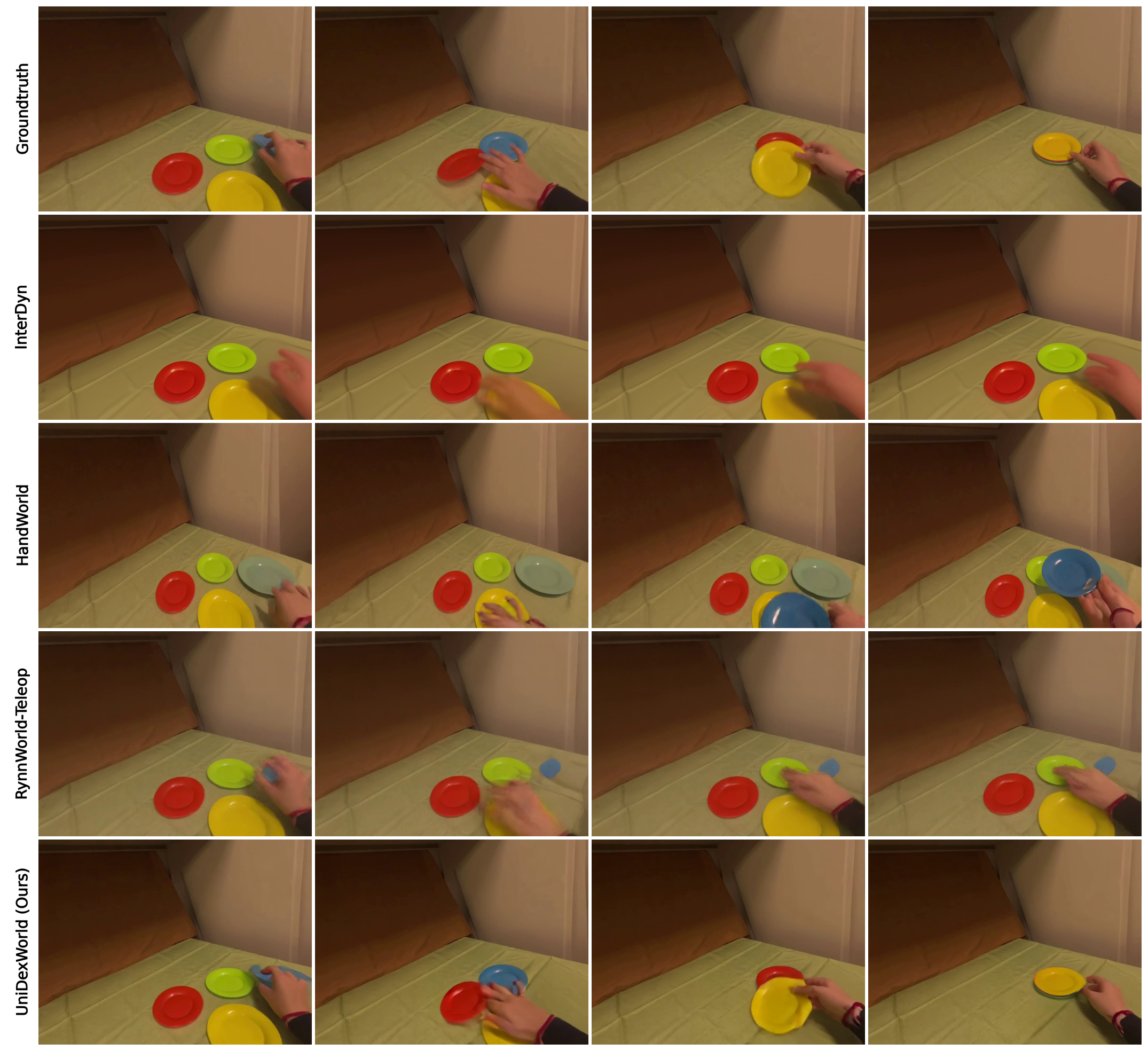}
    \caption{Qualitative comparison of egocentric video generation on the Egodex benchmark. }
    \label{fig:baselines}
\end{figure}
\noindent\textbf{Benchmarks.} We evaluate our framework on three datasets covering human-hand interactions, in-domain robot video generation, and generalization to unseen embodiment and scenes. \textbf{(1) EgoDex} \cite{hoque2026egodex}: To evaluate human-hand interactions, we randomly sample 100 videos from the official test set and report MPJPE and MR for human hands. 
\textbf{(2) EgoSteer-RealWorld} \cite{zhong2026egosteer}: We evaluate in-domain robot video generation on 100 randomly sampled EgoSteer robot videos. For a fair comparison, we post-train the evaluated baselines in this benchmark on the same EgoSteer training set. \textbf{\textbf{(3)} VITRA-TeleData} \cite{li2026vitra}: We randomly sample 60 videos from the test set to assess whether our model can generate dexterous manipulation videos for unseen embodiments and scenes.

\noindent
\textbf{Implementation Details.} We initialize UniDexWorld from Cosmos3-Edge \cite{nvidia2026cosmos3}. We apply zero-initialized linear projections to the camera encoder outputs to facilitate smoother fine-tuning \cite{zhang2023controlnet}. During human pretraining, we train on the full EgoDex training set with a global batch size of 40 using AdamW \cite{loshchilov2019adamw} for 20,000 steps. During post-training, we fine-tune the pretrained model for 10,000 steps using EgoDex for human replay and EgoSteer-RealWorld for robot adaptation. We maintain a power-function exponential moving average (EMA) of the model weights with \(s=0.1\) in both stages. Throughout training, we resize frames to \(512\times384\) and use clips of up to 61 frames at 15 FPS. Further training details are provided in the Appendix.

\noindent\textbf{Baselines.} We compare our model with four baselines on human and dexterous robotic manipulation video generation.  Wan2.2-Fun-5B-Control \cite{wan2025wan} is a general-purpose video generator conditioned on visual control sequences. InterDyn \cite{akkerman2025interdyn} predicts interaction dynamics from an initial image and a motion cue, such as a sequence of hand masks. HandWorld \cite{sun2026handworld} jointly models egocentric video and hand actions using shared condition DiT blocks. RynnWorld-Teleop \cite{zhao2026rynnworldteleop} is a world model for human and robotic egocentric digital teleoperation that uses depth-aware hand-pose skeletons as conditioning inputs. We evaluate all baselines using the metrics defined in \cref{sec:4_2}.  

\begin{table*}[t]
  \centering
  \small
  \caption{\textbf{Action-conditioning ablation results on the EgoDex subset.} For each evaluation metric, \textbf{bold} and \underline{underlined} indicate the best and second-best results, respectively. Params denotes the additional trainable parameters relative to unconditioned video generation.}
  \label{tab:ablation-conditioning}
  \setlength{\tabcolsep}{3pt}
  \resizebox{0.95\textwidth}{!}{%
  \begin{tabular*}{\textwidth}{@{\extracolsep{\fill}}lrrrrrrrrrr@{}}
    \toprule
    & & \multicolumn{4}{c}{\textbf{Quality}} & \multicolumn{3}{c}{\textbf{Geometry}} & \multicolumn{2}{c}{\textbf{Hand Accuracy}} \\
    \cmidrule(lr){3-6}\cmidrule(lr){7-9}\cmidrule(l){10-11}
    \textbf{Mechanisms} & \textbf{Params(M)} & PSNR$\uparrow$ & SSIM$\uparrow$ & LPIPS$\downarrow$ & DINO$\uparrow$ & Depth-Err$\downarrow$ & Cam-Err$\downarrow$ & Flow-Err$\downarrow$ & MPJPE(mm)$\downarrow$ & MR(\%)$\downarrow$ \\
    \midrule
    Channel concat & 1.82
  & 28.2546 & 0.8705 & 0.0975 & 0.9290
  & 13.2242 & \underline{0.0156} & 0.5921 & 23.05 & 19.28 \\
Cross-attention & 51.85
  & 24.8497 & 0.8348 & 0.1618 & 0.8989
  & 22.5859 & 0.0173 & 1.0389 & 37.19 & 46.41 \\
VACE-style & 232.25
  & \underline{28.8078} & \underline{0.8795} & \underline{0.0851} & \textbf{0.9362}
  & \textbf{12.2089} & \textbf{0.0150} & \underline{0.5406}
  & \underline{20.77} & \underline{16.15} \\
AdaLN & 5.36
  & 25.0537 & 0.8435 & 0.1559 & 0.8989
  & 22.4656 & 0.0188 & 1.0100 & 37.39 & 45.50 \\
Ours & 0.00
  & \textbf{28.9984} & \textbf{0.8887} & \textbf{0.0848} & \underline{0.9347}
  & \underline{12.3704} & 0.0164 & \textbf{0.5237}
  & \textbf{20.55} & \textbf{14.91} \\
    \bottomrule
  \end{tabular*}
  }
\end{table*}
\begin{table*}[t]
  \centering
  \small
  \caption{\textbf{Ablation results of training recipe on the EgoDex and EgoSteer-RealWorld.} \textbf{Bold} indicates the best. We report the average scores here. The scores for each individual benchmark are provided in the Appendix.}
  \label{tab:recipe}
  \setlength{\tabcolsep}{3pt}
  \resizebox{0.95\textwidth}{!}{%
  \begin{tabular*}{\textwidth}{@{\extracolsep{\fill}}lrrrrrrrrr@{}}
    \toprule
    & \multicolumn{4}{c}{\textbf{Quality}}
    & \multicolumn{3}{c}{\textbf{Geometry}}
    & \multicolumn{2}{c}{\textbf{Hand Accuracy}} \\
    \cmidrule(lr){2-5}\cmidrule(lr){6-8}\cmidrule(l){9-10}
    \textbf{Training Recipe}
    & PSNR$\uparrow$ & SSIM$\uparrow$ & LPIPS$\downarrow$ & DINO$\uparrow$
    & Depth-Err$\downarrow$ & Cam-Err$\downarrow$ & Flow-Err$\downarrow$
    & MPJPE(mm)$\downarrow$ & MR(\%)$\downarrow$ \\
    \midrule
    Mix post-training w/o pretrain
    & 25.7600 & 0.8506 & 0.0918 & 0.9314
    & 12.1314 & 0.0091 & 0.4885 & 19.59 & 14.99 \\
    Robot-only with pretrain
    & 23.7321 & 0.8119 & 0.1510 & 0.8813
    & 16.6189 & 0.0125 & 0.9201 & 29.37 & 44.34 \\
    Ours
    & \textbf{27.1454} & \textbf{0.8675} & \textbf{0.0775} & \textbf{0.9403}
    & \textbf{11.2146} & \textbf{0.0078} & \textbf{0.4654}
    & \textbf{17.37} & \textbf{12.56} \\
    \bottomrule
  \end{tabular*}
  }
\end{table*}

\subsection{Comparison Results}
\label{sec:5_2}
\begin{figure}[t]
    \centering
    \includegraphics[width=\linewidth]{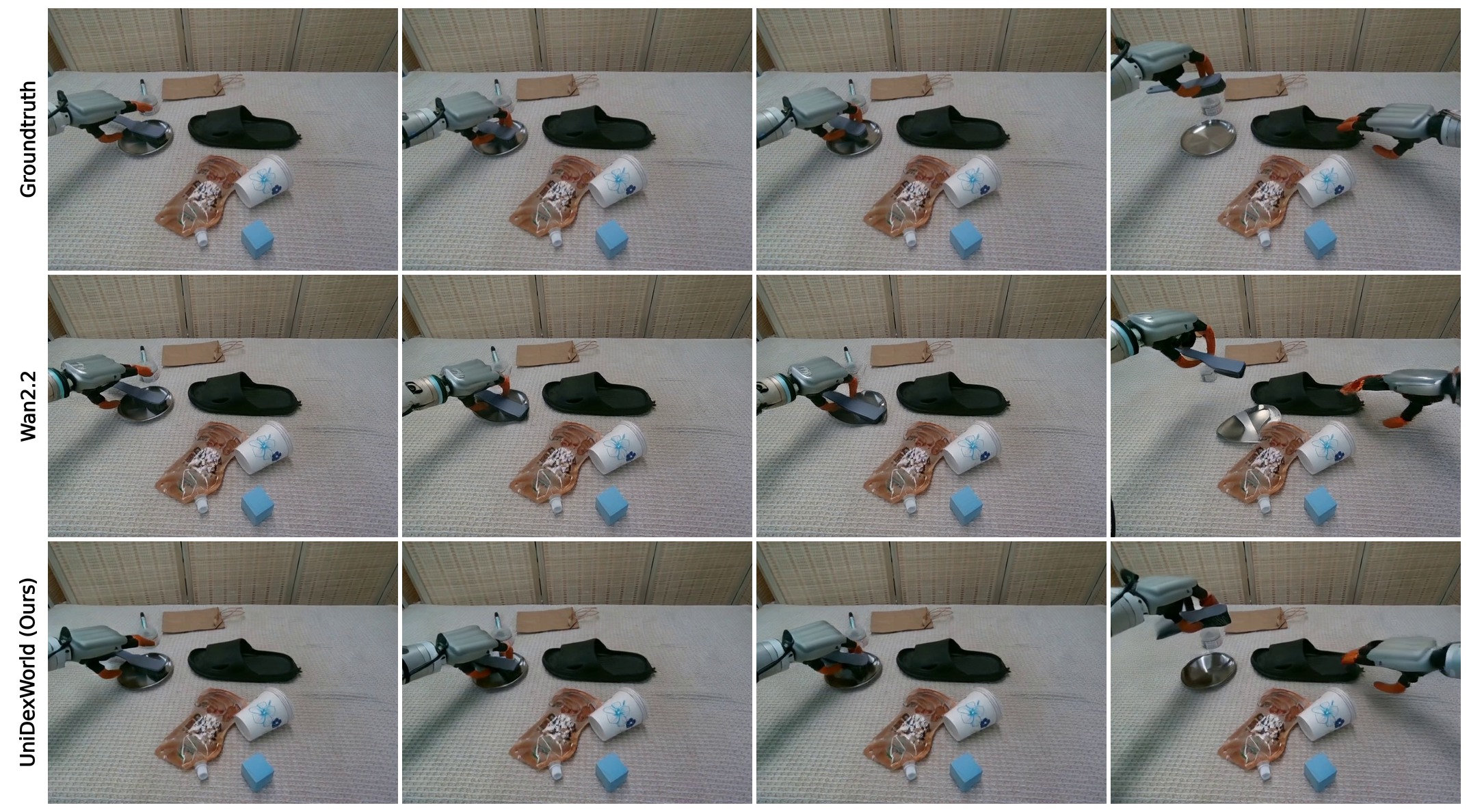}
    \caption{Qualitative comparison of egocentric video generation on the EgoSteer-RealWorld benchmark. }
    \label{fig:baselines_egosteer}
\end{figure}
\cref{tab:comparation} compares UniDexWorld with baselines on human and robotic manipulation video generation. On EgoDex, UniDexWorld achieves the best results across all reported metrics. It reduces MPJPE from 35.59 mm to 17.37 mm and MR from 46.50\% to 12.56\% relative to InterDyn \cite{akkerman2025interdyn}, the strongest baseline on both hand accuracy metrics. Rendering an articulated hand mesh in the target camera view provides cues about finger shape, joint articulation, and surface visibility that are less explicit in InterDyn’s hand masks and RynnWorld-Teleop’s depth-aware skeletons. Compared with HandWorld \cite{sun2026handworld}, UniDexWorld reduces MPJPE from 39.29 mm to 17.37 mm. The qualitative comparisons show that UniDexWorld better preserves hand appearance and generates more plausible hand–object interactions. The qualitative comparisons are shown in \cref{fig:baselines}

On EgoSteer-RealWorld, UniDexWorld outperforms the fine-tuned Wan2.2-Control-5B across all reported metrics and predicts reasonable interactions in robotics domain as shown in \cref{fig:baselines_egosteer}. On VITRA-TeleData, UniDexWorld outperforms Wan2.2-Control-5B on six of seven metrics in the zero-shot setting and on all seven after few-shot adaptation. Using 10\% of the VITRA-TeleData training data (approximately 33 minutes of video) and 300 training steps, adaptation increases PSNR from 19.08 to 21.67 dB and reduces depth error from 29.68 to 18.75. These results demonstrate that UniDexWorld has strong transfer capability to a previously unseen robot embodiment and scenes with limited adaptation data. We also provide more qualitative comparison and failure cases in Appendix.

\subsection{Ablation Studies}
\label{sec:ablation}
\textbf{Action-conditioning Mechanisms.} 
Using UniDexLab, we compare the action-conditioning mechanism of UniDexWorld with four alternatives on an EgoDex subset spanning 16 tasks. We initialize all variants from the same Wan2.2-5B checkpoint and train each for 8,000 optimizer steps with a global batch size of 16. We use AdamW with a constant learning rate of \(5\times10^{-5}\) and a weight decay of 0.01. We evaluate all variants on the same 60 clips under the UniDexLab evaluation protocol.
As shown in \cref{tab:ablation-conditioning}, our method achieves the best results on six of nine metrics, including PSNR, SSIM, LPIPS, flow error, and both hand accuracy metrics. Compared with cross-attention and AdaLN, which condition on numerical action inputs, our method reduces MPJPE from 37.19 mm and 37.39 mm, respectively, to 20.55 mm. This result suggests that rendering hand geometry in the target camera view helps model to bridge the gap between the action modality and the visual modality. Our method also improves all four video quality metrics and both hand accuracy metrics over channel concatenation and against VACE-style conditioning, it improves PSNR, SSIM, LPIPS, and both hand accuracy metrics. While VACE-style conditioning yields the best DINO score and the lowest depth and camera errors, our mechanism spatially aligns the action and video latents and adds no trainable parameters to the video backbone. We also implement this ablation on different backbones and provide the results in Appendix.

\noindent\textbf{Human Pretraining and Mix Post-training.} We ablate the training recipe by adjusting batch sizes to keep exposure to each dataset approximately matched across configurations that use it. As shown in \cref{tab:recipe}, human pretraining improves prediction performance in both the human and robot domains. During post-training, mixing human replay with robot data improves dexterous hand prediction on downstream robot tasks while preserving performance on human motions.

\subsection{Human-to-Dex Video Generation}
\begin{figure}[t]
    \centering
    \includegraphics[width=\linewidth]{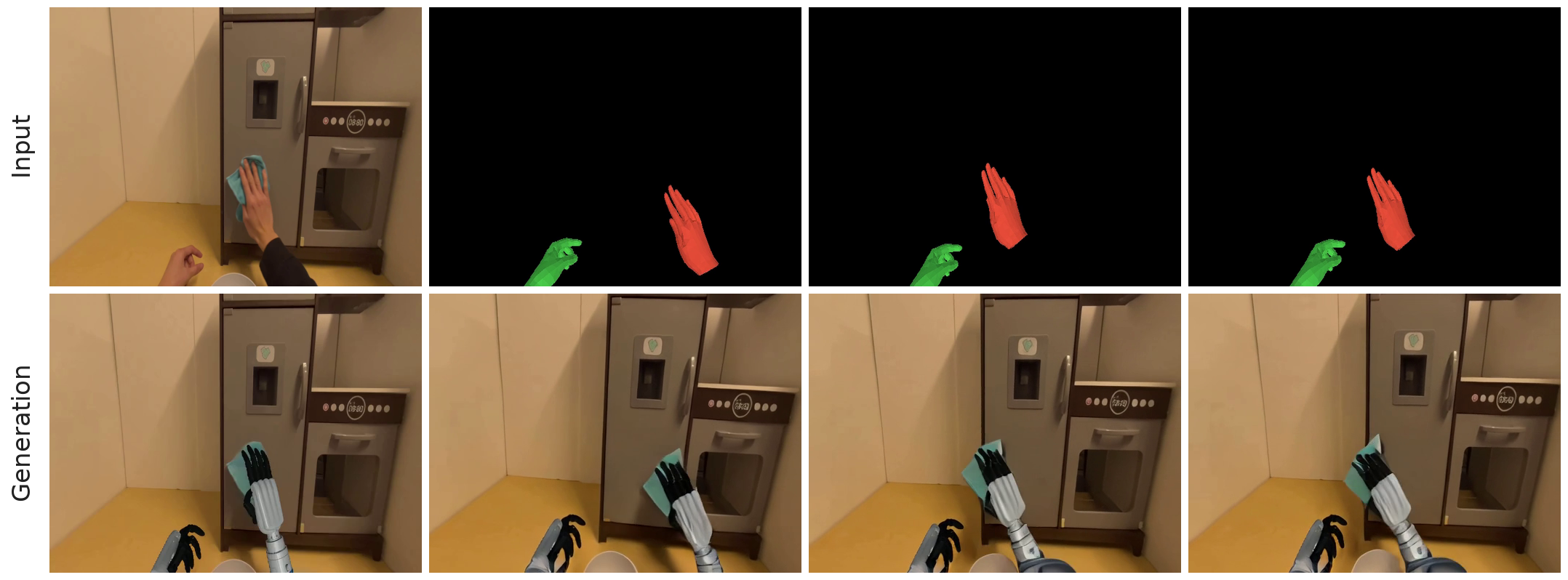}
    \caption{\textbf{Qualitative results of Human-to-Dex.}
The top row shows the initial observation from a human demonstration, followed by the corresponding hand actions rendered in the unified geometric representation.
The bottom row shows frames from the generated video of robotic hands performing the demonstrated actions.}
    \label{fig:human2dex}
\end{figure}
To support action-conditioned simulation, we use UniDexWorld to convert egocentric human demonstrations into robot manipulation videos. Specifically, the pipeline first extracts temporally aligned RGB frames, camera poses, and annotated hand actions from each demonstration. Human hand motions are retargeted onto a target dexterous robot hand, and inverse kinematics (IK) is solved for the robot arm to track human wrist and elbow trajectories. To enhance kinematic feasibility, the robot arm base is permitted to translate within a local neighborhood relative to the human shoulder.
For initial frame construction, SAM 3 \cite{carion2026sam3} segments human arms and hands, after which ProPainter \cite{zhou2023propainter} inpaints the masked regions by leveraging the source video's temporal context. Metric scene depth is then estimated via Depth Anything 3 \cite{lin2026depthanything3} and fused across multiple views while masking out the human regions. Finally, the rendered robot arms and hands are composited into the cleaned frame, utilizing the fused depth map to accurately preserve foreground occlusions in regions with reliable depth estimates. As illustrated in \cref{fig:human2dex}, UniDexWorld successfully generates realistic robot manipulation videos from this initial frame and retargeted actions, with further qualitative results and implementation details provided in the Appendix.

%% file: sec/6_conclusion.tex
\section{Conclusion}
\label{sec:conclusion}
We introduced DexUnity, a framework for action-conditioned video prediction in egocentric dexterous manipulation. Within this framework, UniDexLab provides a unified benchmarking infrastructure for dexterous world models, while UniDexWorld integrates a shared geometric action representation with spatially aligned multimodal conditioning across human and robotic hands. Extensive evaluations demonstrate that UniDexWorld consistently outperforms relevant baselines in preserving both the visual appearance and physical dynamics.

\noindent\textbf{Limitations.} UniDexWorld currently operates with a fixed prediction horizon, which can lead to error accumulation during long-horizon generation. In addition, synthesized objects may occasionally undergo non-physical deformations or abrupt appearance shifts in complex contact scenarios. Future work will explore autoregressive long-horizon rollout, closed-loop policy evaluation, and explicit conditioning on object appearance and geometry priors.
of reference hand--object interactions, while enabling promising cross-embodiment synthesis via Human-to-Dex.


%% file: sec/supp.tex
\twocolumn[
    \begin{center}
        \Large\bfseries Appendix
    \end{center}
    \vspace{0.5em}
]

This Appendix provides additional implementation details and experimental results. Section \ref{supp:1} describes the training and inference settings. Section \ref{supp:evaluation} defines the evaluation metrics for visual quality, geometric consistency, and hand-pose accuracy. Section \ref{sec:C} presents ablation studies on action conditioning with Cosmos-Edge backbone and training strategies. Section \ref{sec:D} provides additional qualitative comparisons and results. Section \ref{sec:E} analyzes failure cases involving object appearance inconsistency and duplication.

\section{Implementation Details}
\label{supp:1}
As described in the main paper, we initialize UniDexWorld from Cosmos3-Edge-4B and train it using a two-stage strategy. During human pretraining, we train the model for 20,000 steps, with 500 warmup steps and a peak learning rate of $8\times10^{-5}$, followed by linear decay to 10\% of the peak learning rate. During post-training adaptation, we fine-tune the pretrained model on a mixture of datasets for 10,000 steps, with 250 warmup steps and a peak learning rate of \(4\times10^{-5}\), followed by the same linear decay schedule.
In both stages, we use a global batch size of 40 and the AdamW optimizer with $(\beta_1,\beta_2)=(0.9,0.99)$ and a weight decay of 0.05. We employ Fully Sharded Data Parallel (FSDP) for memory-efficient distributed training. At inference time, we use a classifier-free guidance scale of \(1.5\) to improve generation quality.

During training, we drop the text conditioning with a probability of \(0.1\) to enable classifier-free guidance. We also employ a condition-forcing strategy to encourage the model to rely on the provided hand actions and camera trajectories by increasing its exposure to heavily corrupted future video latents. Specifically, for each training sample, we draw a noise level $\sigma$ from the original rectified-flow schedule and independently sample $b\sim\mathrm{Bernoulli}(0.3)$. We then adjust the noise level as  $\tilde{\sigma}=\sigma+b\max(0,0.75-\sigma)$.
This adjustment raises the noise level of selected samples with \(\sigma<0.75\) to \(0.75\), while leaving all other samples unchanged. We apply the adjusted noise level \(\tilde{\sigma}\) only to the future video latents through the standard rectified-flow interpolation and provide the corresponding timestep \(\tilde{t}=t\,\tilde{\sigma}/\sigma\) to the model. The first-frame and rendered-action latents remain clean, and camera features are provided at every sampled noise level.

\section{Evaluation Metrics}
\label{supp:evaluation}
We evaluate generated videos from three complementary perspectives: \textbf{visual quality}, \textbf{geometric consistency}, and \textbf{hand-pose accuracy}. All metrics are computed using temporally aligned pairs of generated and ground-truth videos. Unless otherwise specified, we first average each metric over frames within each video and then average the resulting scores across videos, assigning equal weight to each video.

\subsection{Visual Quality}
We evaluate the visual fidelity and perceptual similarity of generated videos using four metrics.

\begin{itemize}
\item \textbf{Peak Signal-to-Noise Ratio (PSNR)} measures pixel-level reconstruction fidelity between generated and ground-truth frames:
\begin{equation}
    \mathrm{PSNR} = 10 \log_{10}
    \left(\frac{255^2}{\mathrm{MSE}}\right),
\end{equation}
where $\mathrm{MSE}$ denotes the mean squared error between two RGB images, with pixel values in \([0,255]\). Higher PSNR indicates greater pixel-level reconstruction accuracy.

\item \textbf{Structural Similarity Index (SSIM)} measures similarity in luminance, contrast, and structure:
\begin{equation}
    \mathrm{SSIM}(x,y) =
    \frac{(2\mu_x\mu_y+C_1)(2\sigma_{xy}+C_2)}
    {(\mu_x^2+\mu_y^2+C_1)(\sigma_x^2+\sigma_y^2+C_2)},
\end{equation}
where \(\mu_x\) and \(\mu_y\) are local means, \(\sigma_x^2\) and \(\sigma_y^2\) are local variances, and \(\sigma_{xy}\) is the local covariance. The constants \(C_1\) and \(C_2\) ensure numerical stability. We compute SSIM on RGB frames using a \(7\times7\) window. Higher SSIM indicates greater structural similarity.

\item \textbf{Learned Perceptual Image Patch Similarity (LPIPS)}
measures perceptual differences between corresponding frames
using deep features extracted from a pretrained AlexNet.
It is defined as
\begin{equation}
\begin{aligned}
\mathrm{LPIPS}(I^g,I^r)
&= \sum_l \frac{1}{H_l W_l} \sum_{h,w} \\
&\quad \mathbf{w}_l^\top
\left(\hat{\phi}_l^g(h,w)
-\hat{\phi}_l^r(h,w)\right)^2,
\end{aligned}
\end{equation}
where $\hat{\phi}_l$ denotes the channel-normalized feature
map at layer $l$, $\mathbf{w}_l$ represents the learned
channel-wise weights, and $H_l$ and $W_l$ denote the spatial
dimensions of the feature map. We normalize RGB images to
$[-1,1]$ before feature extraction. Lower LPIPS indicates
higher perceptual similarity.

\item \textbf{DINO Similarity (DINO)} measures semantic similarity between generated and ground-truth frames using pretrained DINOv3 features. We resize each frame to \(256\times256\), extract global features using DINOv3 ViT-S/16+, and compute their cosine similarity:
\begin{equation}
    \mathrm{DINO} =
    \frac{\phi(I^{g})^\top\phi(I^{r})}
    {\|\phi(I^{g})\|_2\|\phi(I^{r})\|_2},
\end{equation}
where $\phi(\cdot)$ denotes the DINOv3 feature extractor, and $I^{g}$ and $I^{r}$ represent generated and reference frames. Higher DINO similarity indicates greater semantic similarity.
\end{itemize}

\subsection{Geometric Consistency}
\begin{figure}[t]
    \centering
    \includegraphics[width=\linewidth]{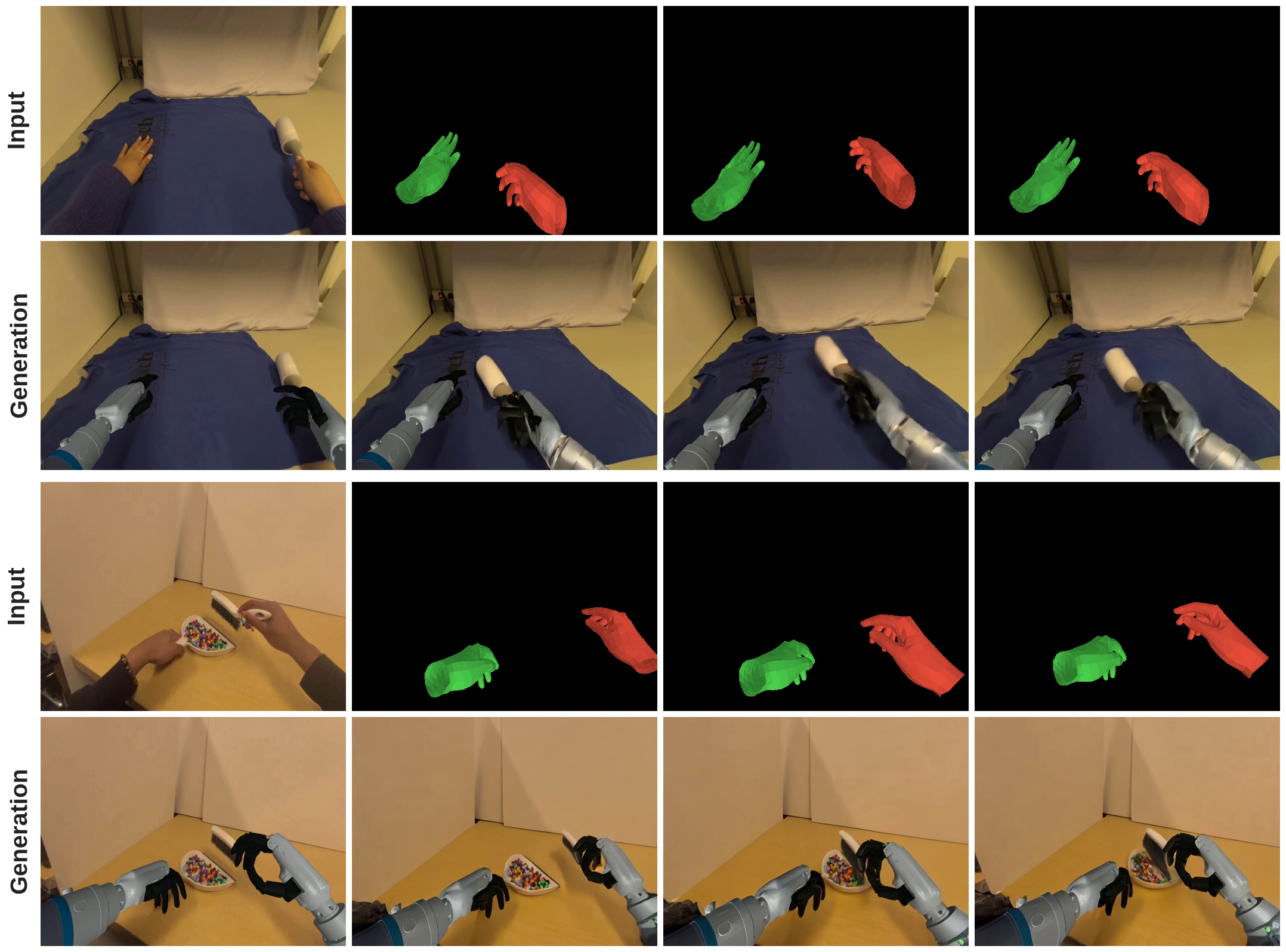}
    \caption{\textbf{Qualitative results of Human-to-Dex generation.} Given an initial frame from a human manipulation video and actions (visualized as colored hand renderings), the pipeline generates robot manipulation videos that follow the specified motions while preserving the scene context and object appearance.}
    \label{fig:human2dex_supp}
\end{figure}
We evaluate scene geometry, camera motion, and temporal motion consistency using depth and camera estimates from Depth Anything 3 and optical flow estimates from RAFT.
\begin{itemize}
\item \textbf{Depth Error (DepthErr)} measures the discrepancy between depth maps estimated from generated and ground-truth videos. For each video, we independently apply min–max normalization across all frames and quantize the resulting depth values to the 8-bit range \([0,255]\). We then compute the root mean squared error:
\begin{equation}
    \mathrm{DepthErr} =
    \sqrt{\frac{1}{T|\Omega|}
    \sum_{t=1}^{T}\sum_{p\in\Omega}
    \left(\widetilde{D}^{g}_t(p)-
    \widetilde{D}^{r}_t(p)\right)^2},
\end{equation}
where \(\widetilde{D}^{g}_t\) and \(\widetilde{D}^{r}_t\) denote the normalized and quantized depth maps for generated and ground-truth frames, respectively, \(T\) is the number of frames, and \(\Omega\) is the pixel domain. Lower DepthErr indicates greater consistency in relative depth.

\item \textbf{Camera Error (CamErr)} measures the discrepancy between camera rays estimated from generated and ground-truth videos. Using the Plücker representation, we encode each pixel ray as a six-dimensional vector:
\begin{equation}
    \mathbf{l}(p) =
    \left[\mathbf{d}(p),\,
    \mathbf{c}\times\mathbf{d}(p)\right],
\end{equation}
where $\mathbf{d}(p)$ is the unit ray direction computed from the estimated camera intrinsics and extrinsics, and \(\mathbf{c}\) is the camera center in world coordinates. We compute the root mean squared error between corresponding Plücker embeddings:
\begin{equation}
    \mathrm{CamErr} =
    \sqrt{\frac{1}{6T|\Omega|}
    \sum_{t=1}^{T}\sum_{p\in\Omega}
    \left\|\mathbf{l}^{g}_t(p)-
    \mathbf{l}^{r}_t(p)\right\|_2^2}.
\end{equation}
Lower CamErr indicates better agreement between the estimated camera rays.

\item \textbf{Optical Flow Error (FlowErr)} measures temporal motion consistency using optical flow estimated by RAFT. We estimate optical flow between consecutive frames in each video and compute the mean endpoint error between corresponding flow fields:
\begin{equation}
    \mathrm{FlowErr} =
    \frac{1}{(T-1)|\Omega|}
    \sum_{t=1}^{T-1}\sum_{p\in\Omega}
    \left\|
    \mathbf{F}^{g}_t(p)-
    \mathbf{F}^{r}_t(p)
    \right\|_2,
\end{equation}
where \(\mathbf{F}^{g}_t\) and \(\mathbf{F}^{r}_t\) denote the optical flow fields from frame \(t\) to frame \(t+1\) in the generated and ground-truth videos, respectively. Lower FlowErr indicates closer agreement with the ground-truth motion.
\end{itemize}

\subsection{Hand Accuracy}
We evaluate hand-pose accuracy and hand preservation using two metrics.

\begin{itemize}
\item \textbf{Mean Per-Joint Position Error (MPJPE)} measures the discrepancy between 3D hand poses reconstructed from generated and ground-truth frames. We use HaMeR to reconstruct 21 joints per hand in both videos and match detected hands by handedness. To remove global translation differences, we align each hand at the wrist before computing the error:
\begin{equation}
    \mathrm{MPJPE} =
    \frac{1}{21}\sum_{j=1}^{21}
    \left\|
    (\mathbf{J}^{g}_j-\mathbf{J}^{g}_0)-
    (\mathbf{J}^{r}_j-\mathbf{J}^{r}_0)
    \right\|_2,
\end{equation}
where \(\mathbf{J}^{g}_j\) and \(\mathbf{J}^{r}_j\) denote the reconstructed joint positions in the generated and ground-truth frames, respectively, and \(\mathbf{J}_0\) denotes the wrist position. We report MPJPE in millimeters, averaged over successfully matched hand instances. Lower MPJPE indicates greater hand-pose accuracy.

\item \textbf{Hand Missing Rate (MR)} measures the proportion of ground-truth hand instances for which the generated video lacks an accurately reconstructed counterpart:
\begin{equation}
    \mathrm{MR} =
    1-\frac{N_{\mathrm{success}}}{N_{\mathrm{ref}}},
\end{equation}
where $N_{\mathrm{ref}}$ is the total number of detected hand instances in the ground-truth videos, and $N_{\mathrm{success}}$ is the number of corresponding generated hand instances that are successfully detected and have an MPJPE below \(30\) mm. MR therefore penalizes both detection failures and inaccurate hand reconstructions. Lower MR indicates better hand preservation and pose accuracy.
\end{itemize}
For the final evaluation, we assign equal weight to each video when averaging the visual quality, depth, camera, and optical flow metrics. MPJPE and MR are instead aggregated over hand instances across the entire evaluation set, using their respective definitions above.
\begin{figure}[t]
    \centering
    \includegraphics[width=\linewidth]{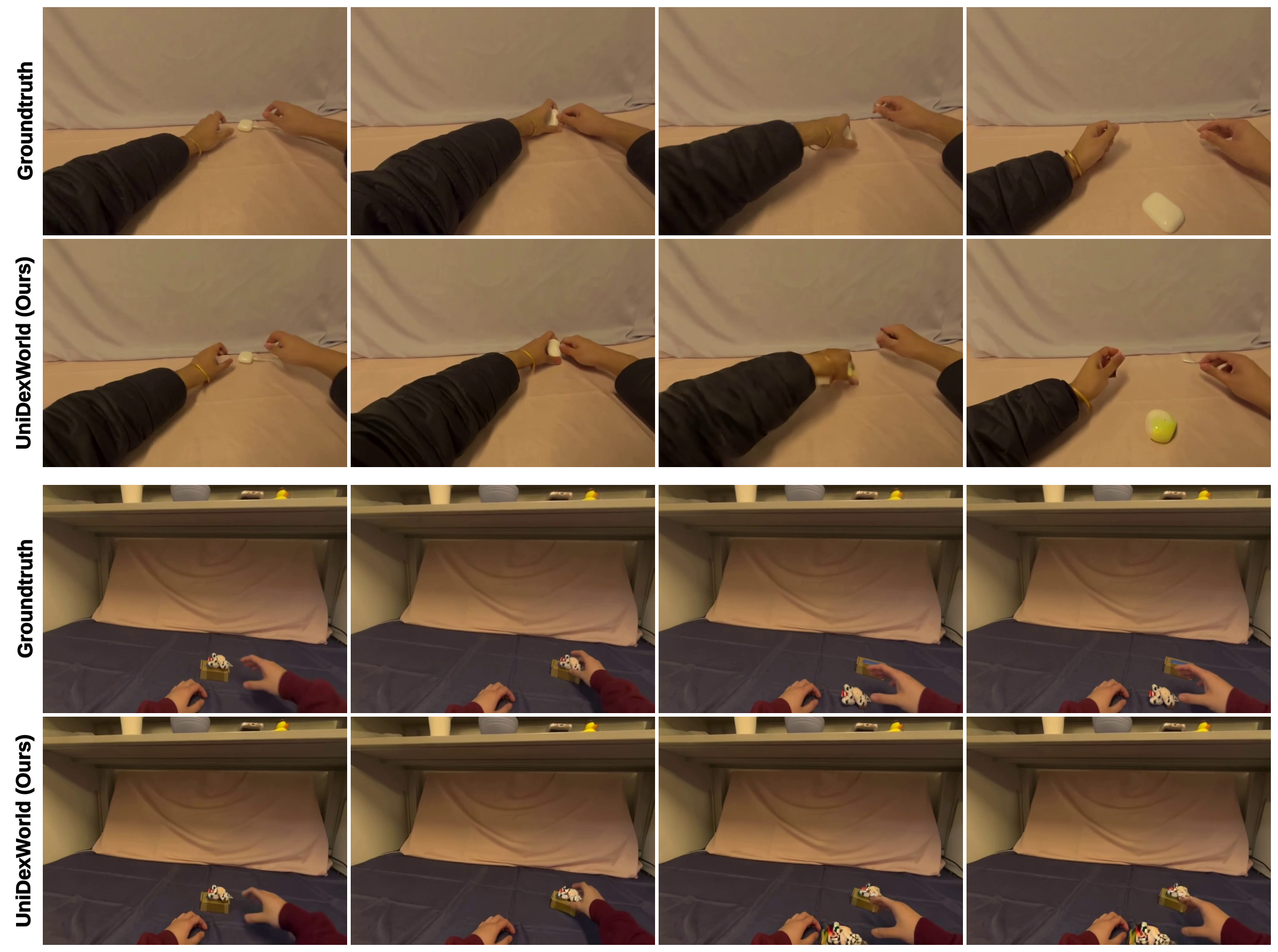}
    \caption{\textbf{Qualitative failure cases of UniDexWorld.} Top: Object appearance and identity inconsistency, where a white earbud case transforms into a green object. Bottom: Object duplication during manipulation, where toy figures are generated at multiple locations simultaneously.}
    \label{fig:failure_cases}
\end{figure}

\section{Additional Experimental Results}
\label{sec:C}
\subsection{Action-conditioning Ablation Studies}
In addition to the results in the main paper, we also conducted an ablation of the action-conditioning mechanisms on the Cosmos-Edge backbone with same EgoDex subset. The results are reported in \cref{tab:ablation-cosmos}. Our conditioning method achieves optimal hand control while maintaining good video quality.
\begin{table*}[t]
  \centering
  \small
  \caption{\textbf{Action-conditioning ablation results on Cosmos-Edge.}}
  \label{tab:ablation-cosmos}
  \setlength{\tabcolsep}{3pt}
  \resizebox{0.95\textwidth}{!}{%
  \begin{tabular*}{\textwidth}{@{\extracolsep{\fill}}lrrrrrrrrrr@{}}
    \toprule
    & & \multicolumn{4}{c}{\textbf{Quality}} & \multicolumn{3}{c}{\textbf{Geometry}} & \multicolumn{2}{c}{\textbf{Hand Accuracy}} \\
    \cmidrule(lr){3-6}\cmidrule(lr){7-9}\cmidrule(l){10-11}
    \textbf{Mechanisms} & \textbf{Params(M)} & PSNR$\uparrow$ & SSIM$\uparrow$ & LPIPS$\downarrow$ & DINO$\uparrow$ & Depth-Err$\downarrow$ & Cam-Err$\downarrow$ & Flow-Err$\downarrow$ & MPJPE(mm)$\downarrow$ & MR(\%)$\downarrow$ \\
    \midrule
    Channel concat & 1.82
  & 23.6987 & 0.8153 & 0.1449 & \underline{0.9090}
  & \underline{14.6507} & 0.0182 & \underline{1.4054} & \underline{19.91} & \underline{17.94} \\
Cross-attention & 51.85
  & 21.0637 & 0.7560 & 0.2075 & 0.8812
  & 21.3557 & 0.0195 & 2.2221 & 32.33 & 40.88 \\
VACE-style & 232.25
  & \textbf{26.8053} & \textbf{0.8568} & \underline{0.1237} & 0.9089
  & 15.3338 & 0.0185 & 1.6358
  & 25.82 & 25.54 \\
AdaLN & 5.36
  & 22.3406 & 0.7795 & 0.1726 & 0.9004
  & 16.3618 & \underline{0.0171} & 1.6067 & 27.76 & 28.03 \\
Ours & 0.00
  & \underline{26.2732} & \underline{0.8477} & \textbf{0.1198} & \textbf{0.9221}
  & \textbf{13.4744} & \textbf{0.0154} & \textbf{1.3291}
  & \textbf{16.52} & \textbf{12.74} \\
    \bottomrule
  \end{tabular*}
  }
\end{table*}

\subsection{Training strategy Ablation Studies}
In this section, we provide the results of the ablation experiments related to Human Pretraining and Mix Post-training in the main paper on each benchmark in \cref{tab:ablaton-training}. Our training strategy is superior to direct mixed training in predicting both human hands and dexterous hands, while also achieving the level of direct post-training and maintaining the ability to predict human hands.
\begin{table*}[t]
  \centering
  \small
  \caption{\textbf{Additional comparation results on EgoDex, EgoSteer-RealWorld and VITRA-TeleData.}}
  \label{tab:ablaton-training}
  \setlength{\tabcolsep}{3pt}
  \resizebox{0.95\textwidth}{!}{%
  \begin{tabular*}{\textwidth}{@{\extracolsep{\fill}}lrrrrrrrrr@{}}
    \toprule
    & \multicolumn{4}{c}{\textbf{Quality}} & \multicolumn{3}{c}{\textbf{Geometry}} & \multicolumn{2}{c}{\textbf{Hand Accuracy}} \\
    \cmidrule(lr){2-5}\cmidrule(lr){6-8}\cmidrule(l){9-10}
    \textbf{Training Recipe} & \shortstack{PSNR $\uparrow$} & SSIM $\uparrow$ & LPIPS $\downarrow$ & DINO $\uparrow$ & Depth-Err $\downarrow$ & Cam-Err $\downarrow$ & Flow-Err $\downarrow$ & \shortstack{MPJPE(mm) $\downarrow$} & \shortstack{MR(\%) $\downarrow$} \\
    \midrule
    \multicolumn{10}{@{}l}{\textbf{EgoDex}} \\
    Mix post-training w/o pretrain & 27.9412 & 0.8806 & 0.0966 & 0.9225 & 11.0847 & 0.0175 & 0.7960 & 19.59 & 15.00 \\
    Robot-only with pretrain & 22.7918 & 0.7918 & 0.2173 & 0.8237 & 20.9896 & 0.0218 & 1.5537 & 29.37 & 44.35 \\
    Ours & \textbf{29.7652} & \textbf{0.9062} & \textbf{0.0697} & \textbf{0.9426} & \textbf{10.3851} & \textbf{0.0123} & \textbf{0.6435} & \textbf{17.37} & \textbf{12.56} \\
    \midrule
    \multicolumn{10}{@{}l}{\textbf{EgoSteer-RealWorld}} \\
    Mix post-training w/o pretrain & 24.3059 & 0.8306 & 0.0886 & 0.9373 & 12.8292 & 0.0034 & 0.2834 & --- & --- \\
    Robot-only with pretrain & \textbf{24.6725} & \textbf{0.8320} & \textbf{0.0847} & \textbf{0.9388} & 12.2482 & 0.0033 & \textbf{0.2865} & --- & --- \\
    Ours & 24.5256 & 0.8287 & 0.0852 & 0.9381 & \textbf{12.0441} & \textbf{0.0033} & 0.2874 & --- & --- \\
    \midrule
    \multicolumn{10}{@{}l}{\textbf{VITRA-TeleData}} \\
    Mix post-training w/o pretrain & 17.3505 & 0.7953 & 0.2369 & 0.7782 & 33.1776 & 0.0104 & 0.7878 & --- & --- \\
    Robot-only with pretrain & 19.0301 & 0.8277 & 0.1924 & 0.8411 & \textbf{29.2760} & 0.0104 & \textbf{0.6645} & --- & --- \\
    Ours & \textbf{19.0762} & \textbf{0.8292} & \textbf{0.1855} & \textbf{0.8442} & 29.6825 & \textbf{0.0081} & 0.6716 & --- & --- \\
    \bottomrule
  \end{tabular*}
  }
\end{table*}

\section{Additional Qualitative Results}
\label{sec:D}
\subsection{Comparison}
\begin{figure*}[t]
    \centering
    \includegraphics[width=\textwidth]{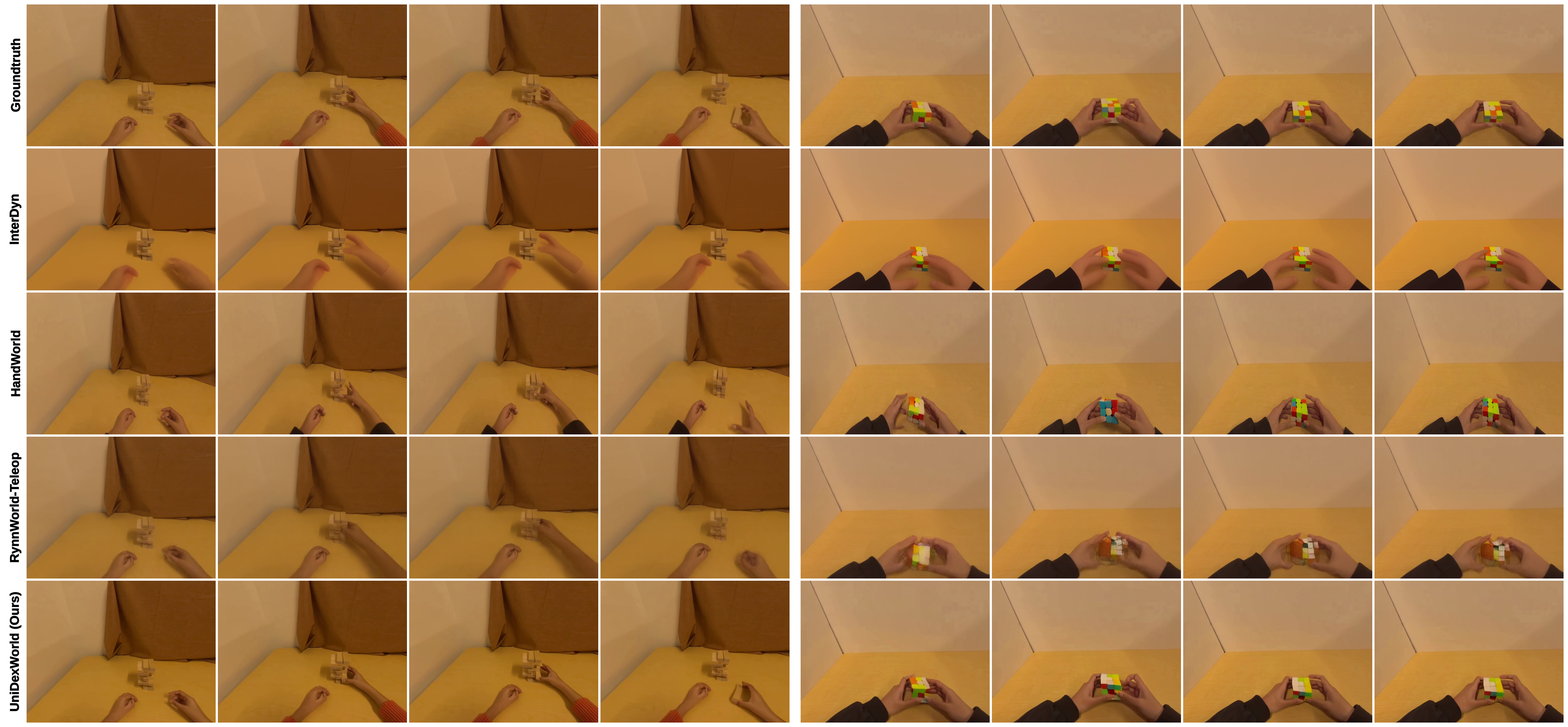}
    \caption{Qualitative comparison of EgoDex benchmark between baseline models and UniDexWorld.}
    \label{fig:compare_egodex}
\end{figure*}

\begin{figure*}[t]
    \centering
    \includegraphics[width=\textwidth]{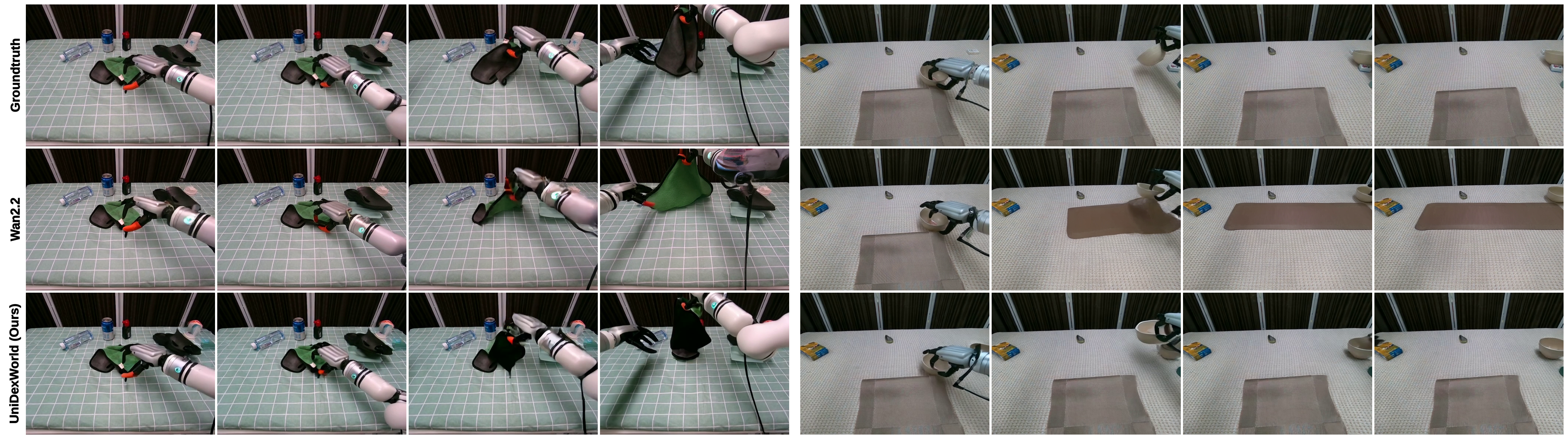}
    \caption{Qualitative comparison of EgoSteer-RealWorld benchmark between baseline models and UniDexWorld.}
    \label{fig:compare_egosteer}
\end{figure*}

\begin{figure*}[t]
    \centering
    \includegraphics[width=\textwidth]{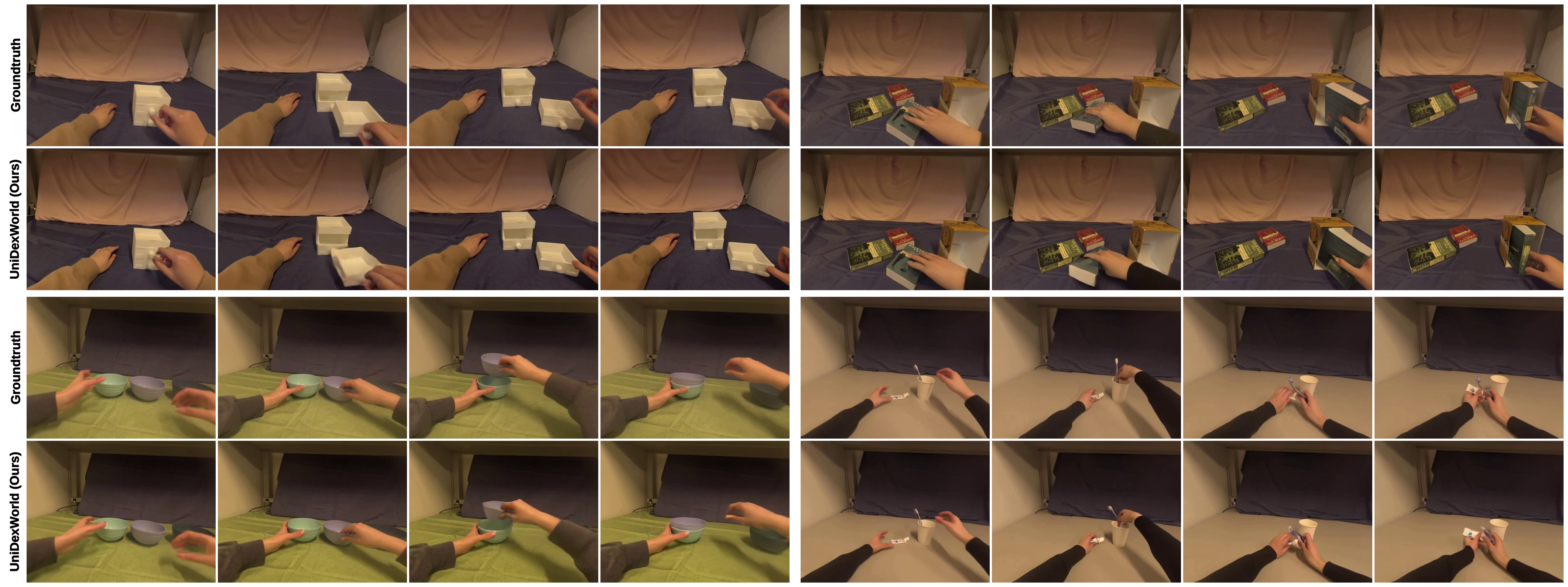}
    \caption{Qualitative comparison of UniDexWorld.}
    \label{fig:compare_1}
\end{figure*}

\begin{figure*}[t]
    \centering
    \includegraphics[width=\textwidth]{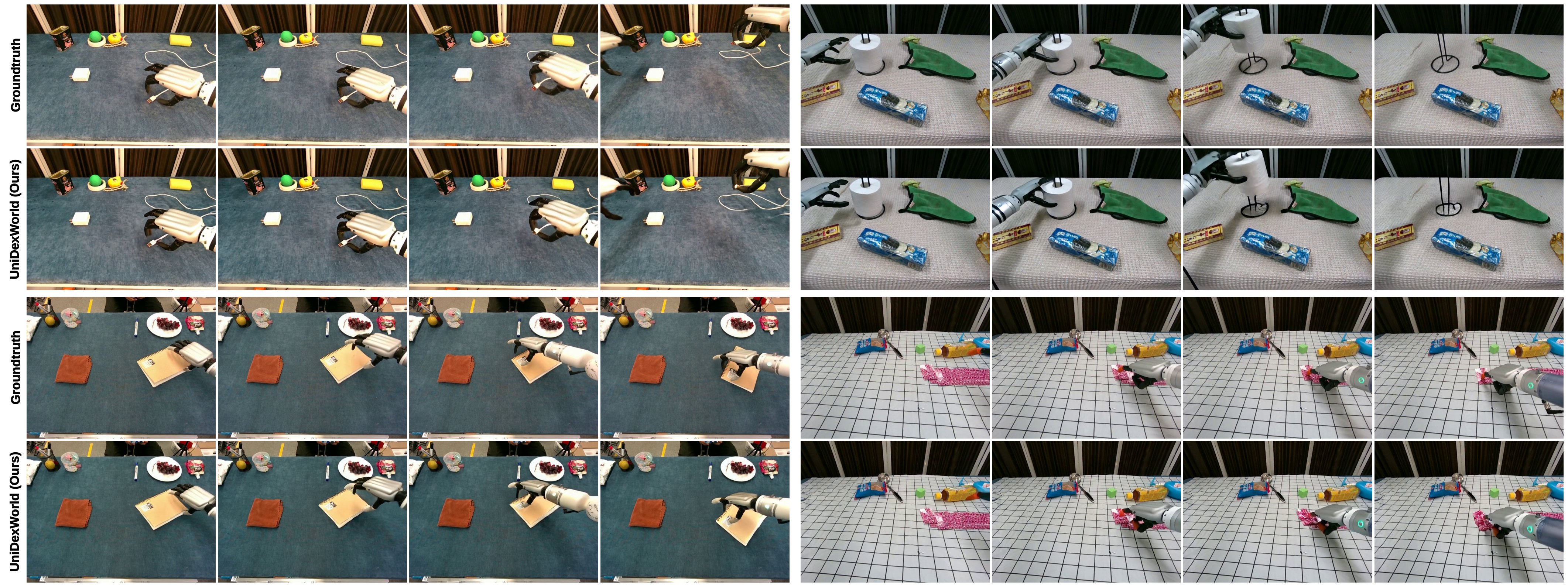}
    \caption{Qualitative comparison of UniDexWorld.}
    \label{fig:compare_2}
\end{figure*}

\cref{fig:compare_egodex,fig:compare_egosteer} present additional qualitative comparisons with the evaluated baselines. UniDexWorld better preserves object shapes and positions relative to the real scene. The grasped objects more closely match their real-world counterparts in color and contour, and hand appearance remains more consistent throughout manipulation. More qualitative results are provided in \cref{fig:compare_1,fig:compare_2}.

\subsection{Human-to-Dex}
\cref{fig:human2dex_supp} presents qualitative results of human-to-dex generation. We showcase two manipulation scenarios: tool use and tabletop interactions. Despite substantial differences in appearance and kinematics between human and robotic hands, our pipeline generates coherent robot manipulation sequences that follow the specified action trajectories while largely preserving the original scene layout and object appearance. These results highlight the potential of our unified framework to generate dexterous robot videos from human manipulation data, supporting cross-embodiment action transfer and robot data generation without paired human–robot videos.


\section{Failure Case Analysis}
\label{sec:E}
\cref{fig:failure_cases} illustrates two failure cases of UniDexWorld. In the first example (top), the generated hand motion largely follows the ground truth, but the manipulated white earbuds gradually transform into a green, rounded object, revealing a loss of object identity and appearance consistency under occlusion. In the second example (bottom), toy figures appear simultaneously inside the manipulated container and on the tabletop, indicating object duplication and violating physical consistency.
These failures suggest that, although action conditioning effectively guides hand motion, modeling manipulated objects remains challenging, particularly during contact-rich interactions and occlusions. Improving object-level temporal consistency and contact-aware physical reasoning is an important direction for future work.
